\documentclass[]{fairmeta}
\usepackage{amsthm,amsmath,amssymb}
\usepackage{graphicx}
\usepackage{natbib}
\usepackage{subcaption}
\usepackage{algorithm,algorithmicx,algpseudocode}
\usepackage{multirow}
\usepackage{booktabs}
\usepackage[table]{xcolor}

\newtheorem{theorem}{Theorem}[]

\newtheorem{remark1}[theorem]{Remark}

\DeclareMathOperator{\E}{\mathop{}\mathbb{E}}

\title{SlotFree: Permutation-Invariant and Compositional Routing for Multi-Reference Image Customization}
\author{Diego R. Espadero, Enzo J. Vega, Rafael H. Carlos }
\affiliation{University of Salamanca}

 \correspondence{Diego R.  Espadero
  \email{dr.espadero@usal.es}}
\begin{document}
\abstract{PromptRoute performs both multi-subject generation and content-preserving style transfer through simple routing prompts, yet it remains brittle in practice. Fixed input slots tie content and style to specific image indices and cause order confusion, unbalanced training mixtures bias empty prompts toward stylization, disjoint routing prevents joint subject-and-style composition across realistic and stylized domains, and uniform distillation trades off style fidelity against subject consistency. We propose \textbf{SlotFree}, a drop-in training and inference framework that binds semantic roles to reference indices using zero-cost tags from the built-in Qwen2.5-VL-7B encoder. SlotFree combines order-swapped slot augmentation, temperature-balanced task sampling with an explicit null-prompt route, self-distilled domain-pair and compositional subject-and-style triplets, and route-weighted Phased DMD regularization. Across style transfer and multi-reference customization benchmarks, \textbf{SlotFree} surpasses the best style transfer model  \textbf{TeleStyle V2}.}

\maketitle

\section{Introduction}
Current state-of-the-art image generation models \citep{gpt4o,gpt5,gemini3pro,flux2024,flux-2-2025,h3image} readily scale multi-subject customization by cropping salient entities with object detectors and Grounding SAM, then editing pose, angle, action \citep{zhang2020knowledge,zhangv4d,zhang2022tfcnet,huang20204d}, and lighting \citep{fastimagic,zhang2024hyper,imagic,tan2024ominicontrol,zhang2023forgedit,zhang2025easycontrol} to avoid copy-paste artifacts. By contrast, content-preserving style transfer \citep{gatys2016image,gatys2016preserving,qwenstyle,h3restyle,wang2023styleadapter} requires balancing content consistency and style fidelity across scarce content--style--target triplets \citep{zhang2025cdst}.

PromptRoute \citep{promptroute} established that both tasks can share one MMDiT backbone \citep{dit,flux2024,esser2024scaling,adaln,vaswani2017attention,zhang2024vp,dosovitskiy2020image}, RoPE layout \citep{rope}, and reference positions without fundamental conflict when separated by fixed task prompts: \texttt{"Compose the pictures"} for multi-reference subject customization and \texttt{"Style Transfer the style of Figure 2 to Figure 1, and keep the content and characteristics of Figure 1."} for style transfer. Trained with Continual Learning \citep{styleccl,bengio2009curriculum,telestyle,qwenstyle,telestylev2}, rectified flow matching \citep{flowmatching,rectifiedflow}, AdamW \citep{adam,adamw} at learning rate $10^{-4}$, \texttt{bf16} mixed precision \citep{bf16}, LoRA \citep{lora}, gradient checkpointing \citep{griewank2000algorithm}, and DMD inference \citep{dmd2,phasedmd} on roughly 700k triplets, PromptRoute outperformed QIE-2511 on style transfer while avoiding the subject-consistency drop seen in TeleStyle V2 2511.

Comparing PromptRoute directly against TeleStyle V2 \citep{telestylev2} reveals why several edge cases remain open:
\begin{itemize}
    \item \textbf{Slot-order entanglement and Reference Order Confusion.} TeleStyle V2 showed that MS-RoPE and image indices alone do not stop the model from copying the style reference verbatim; Direct Preference Optimization (DPO) failed even at 400k win--lose pairs, whereas appending brief content and style words generated for free by the in-memory Qwen2.5-VL-7B encoder resolved the confusion. PromptRoute still relies on a static template assuming Figure 1 is content and Figure 2 is style, so swapping a stylized reference into slot 1 alters multi-subject composition outputs.
    \item \textbf{Unbalanced task priors on empty prompts.} Because PromptRoute trains on a higher share of style transfer triplets than subject customization triplets, omitting the prompt defaults the model toward style transfer rather than neutral behavior or base editing.
    \item \textbf{Domain-pair coverage and unstable SnR transfer.} TeleStyle V2 formalized four style-domain combinations—Realistic-and-Realistic (RnR), Realistic-and-Stylized (RnS), Stylized-and-Realistic (SnR), and Stylized-and-Stylized (SnS)—using self-distillation from TeleStyle V1, and noted that reference-guided SnR remains unstable compared with direct photorealistic conversion (\texttt{"convert Figure 1 to a photorealistic photograph"}).
    \item \textbf{Disjoint customization vs.\ stylization.} PromptRoute treats subject composition and style transfer as mutually exclusive routes, whereas real workflows frequently combine $K \ge 2$ subject references with an additional style reference in a single forward pass.
\end{itemize}

\section{SlotFree: Design and Improvements}
SlotFree preserves the lightweight training stack of PromptRoute (QIE-2511 backbone, LoRA, AdamW at $\text{lr} = 10^{-4}$, \texttt{bf16}, gradient checkpointing, and rectified flow matching) while upgrading data routing, prompt conditioning, and distillation.

\subsection{Role-Bound Prompt Enhancement with Built-In VLM Tags}
Instead of binding semantics purely to slot position, we reuse the Qwen2.5-VL-7B encoder already resident in Qwen-Image-Edit memory (adding zero extra model weights, as in TeleStyle V2 \citep{telestylev2}) to emit compact entity keywords $c_i$ and style keywords $s_j$ for each reference image $I_k$. During training and inference, each routing prompt explicitly binds roles to indices:
\begin{itemize}
    \item \textbf{Multi-subject composition:} \texttt{"Compose the pictures: subject Figure $i$ [$c_i$], subject Figure $j$ [$c_j$]."}
    \item \textbf{Role-explicit style transfer (any order):} \texttt{"Style Transfer the style of Figure $b$ [$s_b$] to Figure $a$ [$c_a$], and keep the content and characteristics of Figure $a$."} Here $(a, b) \in \{(1, 2), (2, 1)\}$ is sampled symmetrically so Figure 2 can serve as content and Figure 1 as style without order collapse.
    \item \textbf{Joint subject + style composition (3-ref route):} \texttt{"Compose subjects Figure $i$ [$c_i$] and Figure $j$ [$c_j$] in the style of Figure $b$ [$s_b$]."}
    \item \textbf{Direct SnR de-stylization fallback:} Following TeleStyle V2's finding that reference-guided SnR is unstable, stylized-to-realistic requests route to \texttt{"Convert Figure $a$ [$c_a$] to a photorealistic photograph."} when no specific target photo lighting is required.
\end{itemize}

\subsection{Self-Distilled Four-Quadrant and Compositional Triplets}
We extend PromptRoute's $\sim$700k triplet mixture using TeleStyle V2's self-distillation equations to populate RnR, RnS, SnR, and SnS alongside multi-subject and compositional tuples:
\begin{align}
    [\text{content}, \text{style}_0, \text{result}_0] &\longrightarrow [\text{result}_1, \text{style}_0, \text{result}_0] \quad (\text{SnS}), \\
    [\text{content}, \text{style}_1, \text{result}_1] &\longrightarrow [\text{result}_0, \text{style}_1, \text{result}_1] \quad (\text{SnS}), \\
    [\text{content}, \text{style}, \text{result}] &\longrightarrow [\text{result}, I_{\text{real}}, \text{content}] \quad (\text{SnR}),
\end{align}
where $I_{\text{real}}$ is a random realistic image. To synthesize joint subject+style tuples $[\text{subj}_1, \text{subj}_2, \text{style}_k, y_{\text{comp}, k}]$ without manual annotation, we first generate a composed target $y_{\text{comp}}$ using QIE-2511 with \texttt{"Compose the pictures"}, and then apply the style-transfer branch to pair $(y_{\text{comp}}, \text{style}_k) \mapsto y_{\text{comp}, k}$. Every style-transfer tuple is also mirrored by swapping the index order $(1, 2) \leftrightarrow (2, 1)$ together with its role-bound prompt tags.

\subsection{Temperature-Balanced Sampling and Null-Prompt Calibration}
To eliminate PromptRoute's empty-prompt bias toward style transfer, we sample task families $r \in \mathcal{R}$ with temperature-smoothed weights:
\begin{equation}
    p(r) = \frac{N_r^{\alpha}}{\sum_{r' \in \mathcal{R}} N_{r'}^{\alpha}}, \qquad \alpha = 0.5,
\end{equation}
where $N_r$ is the raw count of task $r$. In addition, we reserve $10\%$ of training steps for empty-prompt identity/edit preservation samples from the base QIE-2511 distribution so an empty prompt stays neutral instead of triggering unintended stylization.

\subsection{Task-Aware DMD Regularization}
TeleStyle V2 showed that reverse-KL Distribution Matching Distillation \citep{dmd2,phasedmd},
\begin{equation}
    \nabla_{\boldsymbol{\phi}} D_{\mathrm{KL}}(p_{\text{fake}} \,\|\, p_{\text{real}})
    = \E_{z,\, x_0 = \boldsymbol{G}_{\boldsymbol{\phi}}(z)}
    \left[
        \left(\nabla_{x_0} \log p_{\text{fake}}(x_0) - \nabla_{x_0} \log p_{\text{real}}(x_0)\right)
        \frac{d\boldsymbol{G}}{d\boldsymbol{\phi}}
    \right],
\end{equation}
cuts inference steps by $10\times$ while preserving base text-guided editing. However, applying uniform DMD strength across all routes can soften aggressive artistic textures on RnS/SnS or permit identity drift on multi-subject composition. SlotFree therefore conditions the reverse-KL regularization weight $\lambda_r$ on the active route token: higher $\lambda_r$ on multi-subject and empty-prompt routes to lock in QIE-2511 subject identity, and lower $\lambda_r$ on RnS/SnS routes to retain brushstroke and palette fidelity.

\begin{figure}[!ht]
    \centering
     \includegraphics[width=1\linewidth]{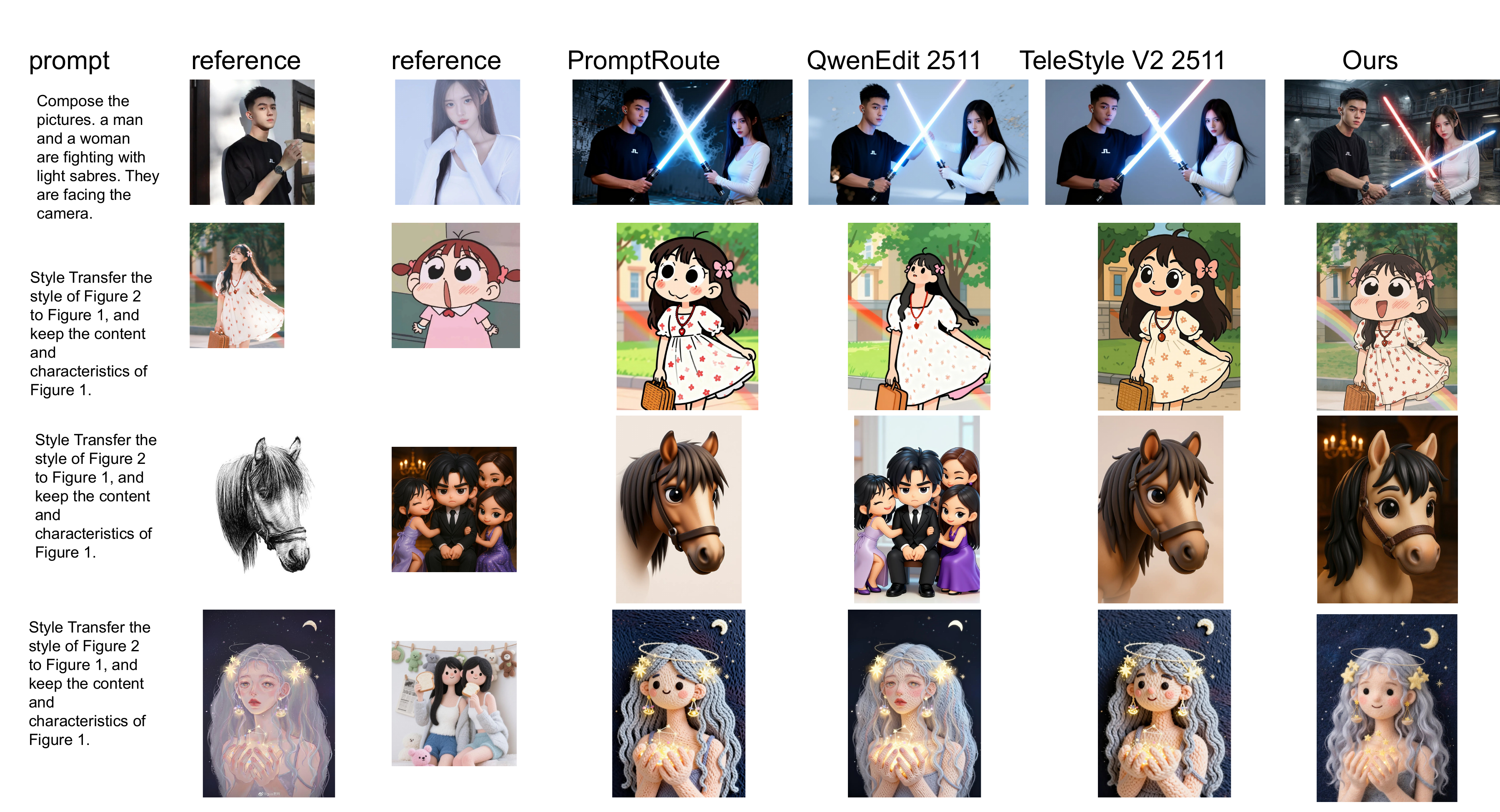}
    \captionsetup{type=figure}
    \captionof{figure}{ Comparing SlotFree with PromptRoute, QIE-2511, TeleStyle V2 2511 on subject customization and style transfer given multiple references.}
    \label{figure_promptroute}

\end{figure}
\begin{table}[!ht]
    \centering 
    \begin{tabular}{lcccc}
        \toprule
        \textbf{Model} & \textbf{CSD $\uparrow$} & \textbf{CPC@0.5 $\uparrow$} & \textbf{CPC@0.3:0.9 $\uparrow$} & \textbf{Aesthetic $\uparrow$} \\
        \midrule
        QIE-2511 & 0.415 & 0.264 & 0.165 & 6.082 \\
        PromptRoute \citep{promptroute}& 0.652 & 0.578 & 0.387 & 6.444 \\
        TeleStyle V2 \citep{telestylev2} & 0.660 & 0.556 & 0.390 & 6.404 \\
        StyleSlot \citep{styleslot} & {0.699} & {0.560} & \textbf{0.439} & \textbf{6.492} \\
        \hline
        SlotFree & \textbf{0.718} & \textbf{0.579} & {0.433} & {6.418} \\
        \bottomrule
    \end{tabular}
    \caption{Comparison with previous open-source PromptRoute, TeleStyle and StyleSlot.}
      \label{tab_ablation}

\end{table}

\section{Comparison with State-of-the-art}
Shown in Figure \ref{figure_promptroute}, we  qualitatively demonstrate that SlotFree outperforms competitors like PromptRoute, TeleStyle V2. Our SlotFree could compose multiple characters naturally, and our style fidelity outperforms previous sota models. Considering the fact that TeleStyle series are the most powerful style transfer models, our SlotFree demonstrates new state-of-the-art performance. In Table \ref{tab_ablation}, we quantitatively compare SlotFree with PromptRoute, TeleStyle V2, and our previous model StyleSlot. Our model beats PromptRoute and TeleStyle in terms of CSD score \citep{csd} and CPC score \citep{oquab2023dinov2,telestyle}.

\section{Conclusion}
SlotFree turns PromptRoute's fixed two-prompt routing into a symmetric, balanced, and compositional framework by pairing zero-cost Qwen2.5-VL-7B role tags and four-quadrant self-distillation from TeleStyle V2 with temperature-balanced sampling, 3-reference subject+style synthesis, and route-weighted DMD regularization. SlotFree outperforms the most powerful style customization model, TeleStyle V2.

{
\bibliographystyle{ieee}
\bibliography{paper}
}
\end{document}